\documentclass[letterpaper]{article} 
\usepackage{aaai2027}  
\usepackage[hyphens]{url}  
\usepackage{graphicx} 
\usepackage{natbib}  
\usepackage{caption} 
\usepackage{algorithm}
\usepackage{algorithmic}
\usepackage{amsmath}
\usepackage{bm}
\usepackage{multirow}
\usepackage{newfloat}
\usepackage{listings}
\DeclareCaptionStyle{ruled}{labelfont=normalfont,labelsep=colon,strut=off} 
\floatstyle{ruled}
\newfloat{listing}{tb}{lst}{}
\floatname{listing}{Listing}
\usepackage{pdfpages}

\usepackage{booktabs}

\title{NDGCNet: A Unified Deep Framework for Cross-Type ncRNA–Drug Resistance Association Prediction}
\author{
    Hang Wei\textsuperscript{\rm 1},
    Guangsheng Huang\textsuperscript{\rm 2},
    Yali Peng\textsuperscript{\rm 2},
    Liang Yu\textsuperscript{\rm 1},
    Shuai Wu\textsuperscript{\rm 1}\corresponding
}
\affiliations{
    \textsuperscript{\rm 1}School of Computer Science and Technology, Xidian University, No. 266, Xinglong Section, Xifeng Road, Xian, Shaanxi 710126, China. \\
    \textsuperscript{\rm 2}School of Artificial intelligence and ComputerScience, Shaanxi Normal University, No. 620, West Chang'an Avenue, Chang'an District, Xi'an, Shaanxi 710119, China.\\
    weihang@xidian.edu.cn, huanggs@snnu.edu.cn, pengyl@snnu.edu.cn,\\
    lyu@xidian.edu.cn, wushuai@xidian.edu.cn

}

\begin{document}

\maketitle

\begin{abstract}

Predicting ncRNA-drug resistance associations helps to understand drug response mechanisms at the molecular level and to promote precision cancer treatment. Despite recent progress, most existing computational methods remain fragmented: they are either tailored to a single ncRNA type or employ separate models trained on type-specific datasets, thereby precluding unified cross-type learning and the joint exploitation of shared resistance patterns. To address this limitation, we propose NDGCNet, a unified framework that integrates multiple ncRNA types into a single learning paradigm for cross-type ncRNA–drug resistance association prediction. Specifically, NDGCNet consists of three key components: (i) a CNN-based multi-modal feature extractor that learns ncRNAs and drug attributes, with contrastive learning to enhance ncRNA type-aware discrimination; (ii) a cross-attention fusion predictor that captures shared resistance patterns across different ncRNA types by modeling interactions between ncRNA and drug representations; and (iii) a graph-constrained space mapping module that preserves neighborhood structures from ncRNA and drug similarity networks. Extensive experiments on miRNA–drug and lncRNA–drug resistance association prediction tasks demonstrate that joint training enables NDGCNet to outperform separately trained variants and state-of-the-art single-type methods, validating its model design for unified cross-type learning and generalization.

\end{abstract}

\begin{links}
    \link{Code}{https://github.com/Gtaizu/NDGCNet}
\end{links}


\section{Introduction}

\begin{figure}
	\centering
	\includegraphics[width=0.47\textwidth]{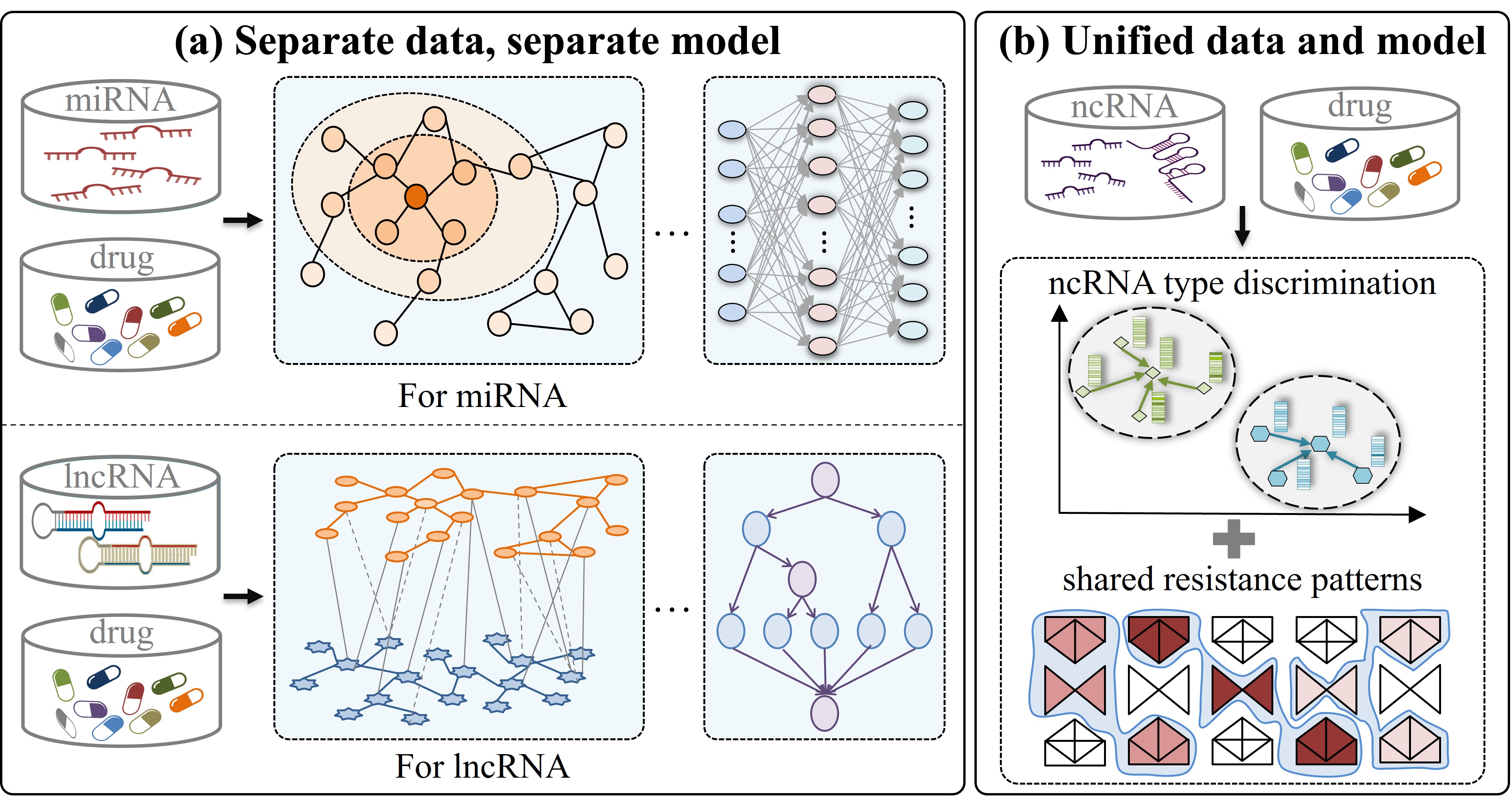}  
	\caption{Motivation of NDGCNet. (a) Existing methods train separate models for each ncRNA type. (b) NDGCNet jointly learns heterogeneous ncRNA–drug resistance data while preserving type-specific and shared patterns.}
	\label{Figure.1}
\end{figure}

Non-coding RNAs (ncRNAs), including microRNAs (miRNAs) \cite{RN118}, long non-coding RNAs (lncRNAs) \cite{RN119}, and circular RNAs (circRNAs) \cite{RN120}, have little or no protein-coding potential and play key roles in cancer progression and therapeutic response \cite{nemeth2024non,coan2024targeting}. Their involvement in drug resistance highlights the importance of identifying ncRNA–drug resistance associations to elucidate resistance mechanisms and facilitate the discovery of potential biomarkers and therapeutic targets \cite{saxena2025egfr,ortolano2026mirna}. However, wet-lab identification of these associations is time-consuming, costly, and difficult to scale across diverse ncRNAs and drugs. Computational approaches therefore provide an efficient and scalable alternative. Existing computational models can be broadly divided into graph-based and discriminative approaches. Graph-based methods model ncRNA–drug associations as graphs to capture global relational patterns \cite{21,22}. However, their reliance on fixed graphs and node-identity features limits generalization to unseen ncRNAs or drugs and neglects intrinsic ncRNA attributes. Discriminative models leverage diverse multimodal features, including ncRNA sequence, expression profiles and drug structural features, to predict associations involving unseen ncRNAs and drugs \cite{23}. Regardless of the model category, existing approaches generally adopt a type-specific training paradigm, with separate model instances trained on datasets for individual ncRNA types, such as miRNAs or lncRNAs, as shown in \textbf{Figure 1(a)}. Different ncRNA types may share drug resistance pathways, but separate training prevents existing models from exploiting these common patterns. Meanwhile, their distinct intrinsic characteristics make direct cross-type learning challenging. This raises a key question: can a unified model capture shared ncRNA–drug resistance patterns while preserving type-specific characteristics?

A successful unified model should jointly leverage multiple ncRNA types and their intrinsic features while mitigating cross-type noise. To achieve this, the model should satisfy two key requirements: (i) at the ncRNA feature level, it should preserve type-specific distinctions, reflecting the inherent differences among ncRNA types; and (ii) at the interaction level, it should capture ncRNA–drug resistance patterns shared across ncRNA types, enabling knowledge transfer between types during unified training. Together, these properties enable the unified model to achieve more accurate and generalizable predictions.

Based on these observations, we propose NDGCNet, a unified framework for cross-type ncRNA–drug resistance association prediction, as shown in \textbf{Figure 1(b)}. NDGCNet comprises three components: a CNN-based multimodal feature extractor (CMFE), a cross-attention fusion predictor (CAFP), and a graph-constrained space mapping module (GCSM). The CMFE uses shallow 1D CNNs to extract drug features and multimodal ncRNA features, including sequence and expression, while type-aware contrastive learning preserves distinctions among ncRNA types. The CAFP tokenizes ncRNA and drug features and applies cross-attention to model fine-grained interactions, thereby capturing shared resistance patterns and enabling cross-type knowledge transfer. The GCSM maps ncRNA and drug features into a latent space and aligns their learned similarities with the corresponding similarity graphs to improve representation quality. Experiments show that NDGCNet jointly trained on the combined miRNA–drug and lncRNA–drug datasets outperforms its separately trained variants and state-of-the-art single-type methods. These results demonstrate that NDGCNet enables unified cross-type learning by capturing shared ncRNA–drug resistance patterns and leveraging complementary information across ncRNA types.

The main contributions of this work are as follows:
\begin{itemize}
	
	\item The CMFE is designed to extract drug features and multimodal ncRNA representations, while contrastive learning preserves distinctions among ncRNA types.
	
	\item The CAFP is designed to model ncRNA-drug interactions via cross-attention and capture shared resistance patterns across ncRNA types.
	
	\item The GCSM is designed to align latent ncRNA and drug similarities with their respective similarity graphs, preserving neighborhood structures.
	
	\item Extensive experiments demonstrate that NDGCNet outperforms separately trained variants and state-of-the-art single-type methods. 
	
\end{itemize}

\section{Related work}
Predicting ncRNA–drug resistance associations has become critical for understanding drug response and guiding therapeutic strategies. Computational approaches can be generally classified into two categorizes: graph-based approaches and discriminative prediction approaches.

\setlength{\parskip}{0pt}
\noindent \textbf{Graph-based approaches.} Graph-based models capture complex biological dependencies by representing entities and interactions as topological structures. AGCLNDA \cite{21} and NDSGCL \cite{22} mitigate bipartite-network sparsity by maximizing consistency across augmented graph views. However, they treat different ncRNA types as homogeneous nodes and rely solely on interaction profiles, overlooking type-specific sequence and regulatory characteristics. Other approaches incorporate intrinsic ncRNA features but focus on association prediction for a single specific ncRNA type. MiGNN2CDS \cite{13} combines circRNA sequences, drug SMILES descriptors, heterogeneous graph convolutions, and metapath-based projections for circRNA–drug sensitivity prediction. HGGN \cite{liu2024hggn} integrates the attributes of miRNA sequence with heterogeneous graph learning and global attention to predict miRNA-drug sensitivity. Similarly, MPHGNN \cite{huang2026mphgnn} models miRNA-drug resistance associations through a metapath-guided heterogeneous graph neural network, exploiting miRNA-gene-drug semantic paths to enhance predictive performance. iNcRD-HG \cite{wei2026semantic} enriches graph context by incorporating lncRNA–miRNA interactions and retains type-specific predictors for separate resistance prediction of lncRNA–drug and miRNA–drug pairs. Despite capturing global topology effectively, these methods generally depend on predefined graphs or independently trained settings, limiting generalization to unseen entities and unified cross-type learning.

\setlength{\parskip}{0pt}
\noindent \textbf{Discriminative prediction approaches.} Discrimination-based methods construct intrinsic features for biological entity pairs and formulate association prediction as binary classification. Unlike graph-based methods that primarily rely on interaction topology, DLST-MDA integrates multiple miRNA and drug attributes to improve robustness \cite{23}, while DeepLDA combines deep neural networks with graph attention to learn lncRNA–drug pair representations \cite{24}. Beyond ncRNA-drug resistance association research, discrimination-based methods have achieved success in other bio-entity interaction prediction tasks. For example, a multi-modal deep learning framework has been shown to improve predictive accuracy of RNA–ligand binding specificity \cite{xia2025deciphering}. In drug–target interaction prediction, attention-based discriminative models capture atomic- and residue-level patterns \cite{bai2023interpretable}, while MultiDRP uses hierarchical attention to integrate multi-scale relationships among features and biomedical entities for drug response prediction \cite{wang2024hierarchical}. For drug–drug interaction prediction, RareDDIE learns dual-granular representations for rare interactions \cite{ren2025predicting}. Although these methods may overlook global network topology, they can flexibly predict associations involving entities absent from prior interaction networks, making them suitable for practical applications.

In summary, most existing methods either rely on predefined association graphs or use intrinsic ncRNA features for discriminative learning, but are typically limited to a single ncRNA type. This restricts cross-type generalization and the exploitation of shared biological signals. In contrast, NDGCNet jointly models ncRNA–drug interactions across ncRNA types while preserving the type-specific characteristics of ncRNAs, achieving state-of-the-art performance in predicting novel resistance associations.

\section{Method}

\begin{figure*}[t]
	\centering
	\includegraphics[width=\textwidth]{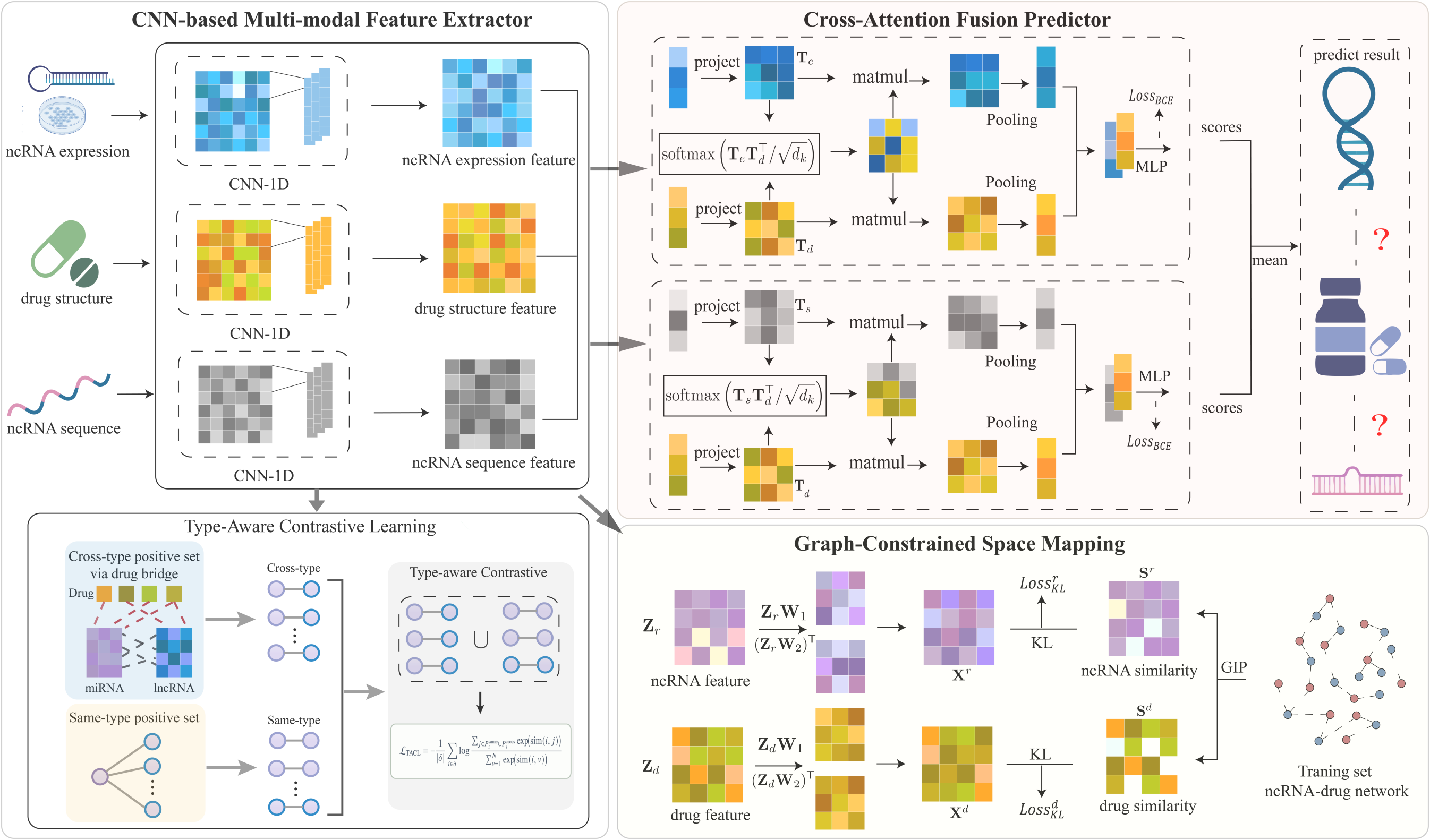} 
	\caption{Framework of NDGCNet: (1) CNN-based multi-modal feature extractor with type-aware contrastive learning for ncRNA and drug representation; (2) cross-attention fusion predictor for modeling ncRNA–drug interactions; (3) graph-constrained space mapping module to preserve relational consistency in embedding space.}        
	\label{Figure.2}                                
\end{figure*}

The framework of NDGCNet is shown in Fig~\ref{Figure.2}. It has three main components: CNN-based Multi-modal Feature Extractor (CMFE), Cross-Attention Fusion Predictor (CAFP), and Graph-Constrained Space Mapping module (GCSM).

\subsection{Feature Construction}

\noindent \textbf{Drug structure feature.} Drug SMILES strings were obtained from PubChem \cite{31} and encoded using ChemBERTa \cite{32}. The resulting latent representations were used to construct the drug feature matrix $\mathbf{H}_d$, where each row represents the structural feature vector of a drug.

\setlength{\parskip}{0.3em}
\noindent \textbf{ncRNA expression feature.} NcRNA expression profiles across 938 cancer cell lines were obtained from the CCLE database \cite{ghandi2019next}. These profiles were used to construct the expression feature matrix $\mathbf{H}_e$, where each row represents the expression levels of an ncRNA across all cell lines.

\setlength{\parskip}{0pt}
\noindent \textbf{ncRNA sequence feature.} The nucleotide sequences of ncRNA were collected from miRbase \cite{28} and NCBI \cite{29}. We employed RNAincoder \cite{33} to generate complementary representations through multiple encoding strategies. Details of the sequence descriptors are provided in supplementary materials. These descriptors were concatenated and transformed into a unified ncRNA sequence feature matrix $\mathbf{H}_s$.

\subsection{Multi-Modal CNN Feature Extractor}

Considering the complementary information among different modalities and successful applications of multi-source fusion in biomedical research \cite{10488692,LUO2026104363}, multi-modal CNN\cite{46} feature extractor is developed to capture latent characteristics of ncRNAs and drug molecules. These modules share an identical architecture while maintaining independent parameters, thereby comprehensively capturing discriminative patterns at multiple scales for each modality. This process can be described as:
\begin{equation}
	\bm{\mathrm{Z}}^i = \sigma\Big(\text{CNN}_i\big(\bm{\mathrm{H}}^{(i-1)}, k\big)\Big), \quad k = 3, 5, 7
\end{equation}
where $i$ and $k$ denote the index of CNN layer and kernel size of the convolution, respectively. $\sigma(\cdot)$ denotes the activation function, and $\mathbf{H}$ represents the input feature matrix. The multi-modal CNN is applied to the drug, ncRNA expression, and ncRNA sequence features, $\mathbf{H}_d$, $\mathbf{H}_e$, and $\mathbf{H}_s$, to obtain the corresponding embeddings $\mathbf{Z}_d$, $\mathbf{Z}_e$, and $\mathbf{Z}_s$. For simplicity, the ncRNA expression and sequence embeddings, $\mathbf{Z}_e$ and $\mathbf{Z}_s$, are collectively referred to as the ncRNA features $\mathbf{Z}_r$.

\setlength{\parskip}{0pt}
\noindent \textbf{Type-aware contrastive learning.} To enhance the discriminability of representations for different types of ncRNAs, we design a type-aware contrastive learning strategy. The similarity between any two ncRNAs is defined as:
\begin{equation}
	\mathrm{sim}(i,j) = \frac{h_i^{\mathsf{T}} h_j}{\tau}
\end{equation}
where $\tau$ is the temperature parameter, $h_i$ and $h_j$ denote the feature vectors of the $i$-th and $j$-th ncRNAs, respectively. For each ncRNA node $i$, the other nodes of the same type are considered as the positive sample set:
\begin{equation}
	\mathrm{P}_i^{\mathrm{same}} = \{\, j \mid \mathrm{type}(i) = \mathrm{type}(j), \, j \neq i \,\}
\end{equation}
Cross-type positive pairs are selected using only the learned ncRNA and drug embeddings. For each ncRNA $i$, the vector $\mathbf{r}_i$ records the inner products of its embedding with a common set of drug embeddings, one entry per drug. The dot product $\mathbf{r}_i^{\mathsf{T}}\mathbf{r}_j$ then gives the score for each miRNA--lncRNA pair $(i,j)$. The top $K$ pairs in the global ranking serve as cross-type positives. The value of $K$ was set to 512 based on the sensitivity analysis reported in the supplementary material. For each ncRNA $i$, $\mathrm{P}_i^{\mathrm{cross}}$ denotes the set of its partners among these selected pairs. Based on the InfoNCE loss \cite{36}, the contrastive learning objective is defined for each node $i$ that has at least one positive sample: 
\begin{equation}
	\mathcal{L}_{\mathrm{TACL}}
	= - \frac{1}{|\delta|} 
	\sum_{i \in \delta} 
	\log 
	\frac{
		\sum_{j \in \mathrm{P}_i^{\mathrm{same}} \cup \mathrm{P}_i^{\mathrm{cross}}} \exp(\mathrm{sim}(i,j))
	}{
		\sum_{v=1}^{N} \exp(\mathrm{sim}(i,v))
	}
\end{equation}
where $\delta$ denotes the set of nodes that have positive samples, and $N$ denotes the total number of nodes involved in the contrastive learning process.

\subsection{Cross-Attention Fusion Predictor}
The cross-attention fusion predictor aims to model fine-grained ncRNA–drug resistance patterns and predict novel associations. Specifically, each ncRNA and drug embedding was first projected to a higher-dimensional space and decomposed into multiple tokens. The feature of the $i$-th ncRNA and the $j$-th drug is then reshaped into $\mathbf{T}_r^i$ and $\mathbf{T}_d^j$, respectively, which can be formulated as:
\begin{align}
	\bm{\mathrm{T}}_r^i &= \text{reshape}\Big(\bm{\mathrm{W}}_r \, \bm{\mathrm{Z}}_r^i\Big), \label{eq:T_r} \\
	\bm{\mathrm{T}}_d^j &= \text{reshape}\Big(\bm{\mathrm{W}}_d \, \bm{\mathrm{Z}}_d^j\Big), \label{eq:T_d}
\end{align}
where $\mathbf{W}_r$ and $\mathbf{W}_d$ denote trainable linear projection matrices, $\mathbf{Z}_r^i$ and $\mathbf{Z}_d^j$ denote the features of the $i$-th ncRNA and the $j$-th drug, respectively. Bidirectional cross-attention mechanism \cite{37,38} is introduced, allowing ncRNA and drug to attend to each other for capturing complementary information between the two modalities, while also extracting shared patterns underlying drug resistance across different types of ncRNAs:
\begin{align}
	\bm{\mathrm{A}}_r^i &= \text{CrossAttention}\big(\bm{\mathrm{T}}_r^i, \bm{\mathrm{T}}_d^j, \bm{\mathrm{T}}_d^j\big), \label{eq:A_r} \\
	\bm{\mathrm{A}}_d^j &= \text{CrossAttention}\big(\bm{\mathrm{T}}_d^j, \bm{\mathrm{T}}_r^i, \bm{\mathrm{T}}_r^i\big), 
\end{align}
\begin{equation}
	h_r^i = \frac{1}{\text{dim}} \sum_{t=1}^{\text{dim}} \bm{\mathrm{A}}_r^i[t]
\end{equation}
\begin{equation}
	h_d^j = \frac{1}{\text{dim}} \sum_{t=1}^{\text{dim}} \bm{\mathrm{A}}_d^j[t]
\end{equation}
where $\bm{\mathrm{A}}_r^i$ and $\bm{\mathrm{A}}_d^j$ denote the feature matrices of the $i$-th ncRNA and the $j$-th drug, respectively, and dim represents the feature dimension. $h_r^i$ and $h_d^j$ denote the feature vectors of the $i$-th ncRNA and the $j$-th drug, respectively.

\subsection{Graph-Constrained Space Mapping Module} 
The graph-constrained space mapping module aims to impose homogeneous relational constraints to preserve structural consistency in the embedding space. We construct the functional similarity matrices for ncRNAs and drugs based on the Gaussian Interaction Profile (GIP), respectively \cite{39,45}. To prevent data leakage, the similarity matrices are computed using only the training set. $\mathbf{Y}^{\mathrm{train}} \in \mathbf{R}^{N_r \times N_d}$ denotes the prior ncRNA-drug resistance adjacency matrix in the training set, where $N_r$ and $N_d$ are the numbers of ncRNAs and drugs. For example, the interaction profile of ncRNA $i$ is given by the $i$-th row $y_i \in \mathbf{R}^{N_d}$. Define the kernel bandwidth $\gamma$ as the inverse of the mean squared norm: 
\begin{equation}
	\gamma
	= \frac{1}{\frac{1}{N_r}\sum_{i=1}^{N_r} \lVert y_i \rVert^{2}}
\end{equation}
Then compute the pairwise squared Euclidean distance \cite{40} between ncRNAs $i$ and $j$:
\begin{equation}
	d_{ij}^{2} = \lVert y_i - y_j \rVert^{2}
\end{equation}
Obtain the Gaussian Interaction Profile (GIP) similarity:
\begin{equation}
	S_{ij}^{r}
	= \exp\!\left( - \gamma \, d_{ij}^{2} \right)
\end{equation}
Finally, $\mathbf{S}^{r} \in \mathbf{R}^{N_r \times N_r}$ is obtained, representing the GIP similarity matrix among ncRNAs. Similarly, we compute the GIP similarity matrix for drugs, denoted as $\mathbf{S}^{d} \in \mathbf{R}^{N_d \times N_d}$. The process of obtaining the model-based node similarity matrix $\mathbf{X}$ can be described as follows:
\begin{equation}
	\mathbf{X} = \mathrm{softmax} \Bigl( \mathbf{Z} \mathbf{W}_1 \, (\mathbf{Z} \mathbf{W}_2)^{\mathsf{T}} \Bigr)
\end{equation}
where $\mathbf{W}_1$ and $\mathbf{W}_2$ are learnable linear projection matrices, and the softmax operation is applied in a row-wise manner. Specifically, by taking $\mathbf{Z}^d$, $\mathbf{Z}^e$, and $\mathbf{Z}^s$ as inputs, we obtain the corresponding similarity matrices $\mathbf{X}^d$, $\mathbf{X}^e$ and $\mathbf{X}^s$, respectively. KL divergence–based regularization term \cite{41,47} is introduced to enforce consistency between the model-based similarity distribution and the Gaussian Interaction Profile similarity distribution constructed from the training set. Taking drugs as an example, the process can be described as follows:
\begin{equation}
	\mathcal{L}_{\mathrm{KL}}^d
	= \bigl( {1} / \sum_{i=1}^{N_d} \sum_{j=1}^{N_d} 
	\mathbf{S}_{ij}^{d} \, \log \frac{\mathbf{S}_{ij}^{d}}{\mathbf{X}_{ij}^{d}})
\end{equation}
Similarly, the KL divergence terms corresponding to the expression features and the sequence features can be obtained, and the overall KL divergence loss is defined as:
\begin{equation}
	\mathcal{L}_{\mathrm{KL}} 
	= \mathcal{L}_{\mathrm{KL}}^e + \mathcal{L}_{\mathrm{KL}}^s + \mathcal{L}_{\mathrm{KL}}^d
\end{equation}

\begin{table*}
	\centering
	\setlength{\tabcolsep}{3pt}
	\small
	\begin{tabular*}{\textwidth}{@{\extracolsep{\fill}} cclcccccc}
	\toprule
		train & test & Method & AUC & AUPR & ACC & F1 & MCC & BS \\
        \midrule
		\multirow[c]{5}{*}{miRNA}
		& \multirow[c]{5}{*}{miRNA} 
		& DLST & 0.8996$\pm$0.0023 & \underline{0.8856$\pm$0.0034} & 0.8384$\pm$0.006 & \textbf{0.8455$\pm$0.0021} & 0.6867$\pm$0.0068 & 0.1225$\pm$0.0014 \\
		& & DeepLDA & \underline{0.9313$\pm$0.0008} & 0.8785$\pm$0.0042 & \underline{0.8805$\pm$0.0024} & 0.8306$\pm$0.0009 & \underline{0.7416$\pm$0.0017} & \underline{0.1081$\pm$0.0006} \\
		& & AGCLNDA & 0.9164$\pm$0.0037 & 0.8665$\pm$0.0068 & 0.8703$\pm$0.0066 & 0.8130$\pm$0.0079 & 0.7153$\pm$0.0120 & 0.1823$\pm$0.0180 \\			
		& & NDSGCL & 0.8094$\pm$0.0038 & 0.6754$\pm$0.0023 & 0.7394$\pm$0.0107 & 0.6703$\pm$0.0043 & 0.4805$\pm$0.0059 & 0.1772$\pm$0.0039 \\
		& & NDGCNet & \textbf{0.9406$\pm$0.0032} & \textbf{0.8873$\pm$0.0024} & \textbf{0.8870$\pm$0.0036} & \underline{0.8383$\pm$0.0052} & \textbf{0.7577$\pm$0.0079} & \textbf{0.1049$\pm$0.0097} \\
		\midrule
		\multirow[c]{5}{*}{ncRNA}
		& \multirow[c]{5}{*}{miRNA} 
		& DLST & 0.8504$\pm$0.0042 & 0.8139$\pm$0.0063 & 0.7871$\pm$0.0042 & 0.7958$\pm$0.0069 & 0.5777$\pm$0.0085 & 0.1868$\pm$0.0008 \\
		& & DeepLDA & \underline{0.9256$\pm$0.0012} & \underline{0.8787$\pm$0.0029} & \underline{0.8732$\pm$0.0037} & \textbf{0.8606$\pm$0.0102} & \underline{0.7233$\pm$0.0113} & \underline{0.1156$\pm$0.0071} \\
		& & AGCLNDA & 0.8375$\pm$0.0058 & 0.7629$\pm$0.0064 & 0.8157$\pm$0.0082 & 0.7156$\pm$0.0048 & 0.5800$\pm$0.0037 & 0.1993$\pm$0.0075 \\
		& & NDSGCL & 0.6990$\pm$0.0116 & 0.6091$\pm$0.0161 & 0.7146$\pm$0.0177 & 0.5936$\pm$0.0092 & 0.3757$\pm$0.0120 & 0.1970$\pm$0.0096 \\
		& & NDGCNet & \textbf{0.9491$\pm$0.0026} & \textbf{0.8923$\pm$0.0052} & \textbf{0.8893$\pm$0.0039} & \underline{0.8472$\pm$0.0077} & \textbf{0.7593$\pm$0.0109} & \textbf{0.1083$\pm$0.0114} \\
		\midrule
		\multirow[c]{5}{*}{lncRNA}
		& \multirow[c]{5}{*}{lncRNA} 
		& DLST & 0.9604$\pm$0.0046 & \underline{0.9606$\pm$0.0008} & 0.9219$\pm$0.0045 & 0.9205$\pm$0.0050 & 0.8447$\pm$0.0090 & \underline{0.0752$\pm$0.0046} \\
		& &DeepLDA & \underline{0.9674$\pm$0.0031} & 0.8988$\pm$0.0171 & \underline{0.9484$\pm$0.0069} & \underline{0.9248$\pm$0.0103} & \underline{0.8865$\pm$0.0157} & 0.0809$\pm$0.0377 \\
		& & AGCLNDA & 0.6808$\pm$0.0112 & 0.6601$\pm$0.0138 & 0.7470$\pm$0.0186 & 0.5745$\pm$0.0167& 0.4075$\pm$0.0337 & 0.1943$\pm$0.0037 \\			
		& & NDSGCL & 0.7853$\pm$0.0115 & 0.7911$\pm$0.0060 & 0.8825$\pm$0.0046 & 0.8099$\pm$0.0056 & 0.7305$\pm$0.0105 & 0.2071$\pm$0.0105 \\
		& & NDGCNet & \textbf{0.9778$\pm$0.0011} & \textbf{0.9626$\pm$0.0051} & \textbf{0.9497$\pm$0.0033} & \textbf{0.9300$\pm$0.0064} & \textbf{0.8995$\pm$0.0085} & \textbf{0.0484$\pm$0.0024} \\
        \midrule
        \multirow[c]{5}{*}{ncRNA}
		& \multirow[c]{5}{*}{lncRNA}
        & DLST & 0.9426$\pm$0.0047 & 0.9022$\pm$0.0015 & 0.9021$\pm$0.0032 & \underline{0.9047$\pm$0.0079} & 0.8050$\pm$0.0029 & \underline{0.0871$\pm$0.0057} \\
		& & DeepLDA & \underline{0.9684$\pm$0.0075} & \underline{0.9219$\pm$0.0009} & \underline{0.9367$\pm$0.0087} & 0.9017$\pm$0.0063 & \underline{0.8562$\pm$0.0026} & 0.1924$\pm$0.0263 \\
		& & AGCLNDA & 0.6543$\pm$0.0068 & 0.5944$\pm$0.0098 & 0.5899$\pm$0.0140 & 0.5921$\pm$0.0124 & 0.3328$\pm$0.0412 & 0.1927$\pm$0.0036 \\
		& & NDSGCL & 0.8919$\pm$0.0081 & 0.8020$\pm$0.0031 & 0.8250$\pm$0.0067 & 0.7774$\pm$0.0049 & 0.6591$\pm$0.0072 & 0.2458$\pm$0.0041 \\
        & & NDGCNet & \textbf{0.9881$\pm$0.0026} & \textbf{0.9665$\pm$0.0028} & \textbf{0.9617$\pm$0.0042} & \textbf{0.9431$\pm$0.0064} & \textbf{0.9144$\pm$0.0095} & \textbf{0.0372$\pm$0.0030} \\
		\bottomrule
	\end{tabular*}
	\caption{Performance comparison under four training and testing settings. The Train and Test columns represent the training and test data, respectively, where “ncRNA” in the Train column denotes the combined miRNA and lncRNA data.}
	\label{Table 1}
\end{table*}

\subsection{Model Training and Optimization}

The bidirectional cross-attention mechanism captures the interactions between ncRNA and drug features, and the resulting vectors are finally fed into a multilayer perceptron to obtain the association probability:
\begin{equation}
	\hat{y}_{ij} = \mathrm{MLP}\bigl( h_r^{i} \,\|\, h_d^{j} \bigr)
\end{equation}
The binary cross-entropy \cite{42} loss function is employed to measure the discrepancy between the predicted values and the ground-truth labels.
\begin{equation}
	\mathcal{L}_{\mathrm{BCE}}
	= - \bigl[\, y \log \hat{y} + (1 - y)\log(1 - \hat{y}) \,\bigr]
\end{equation}
Accordingly, considering the prediction accuracy of the ncRNA-drug resistance association task, as well as the relational constraints among homogeneous nodes and the discriminative capability across different ncRNA subtypes, the final optimization loss of our model is defined as follows:
\begin{equation}
	\mathcal{L}_{\mathrm{total}}
	= \mathcal{L}_{\mathrm{BCE}} + \mathcal{L}_{\mathrm{KL}} + \mathcal{L}_{\mathrm{TACL}}
\end{equation}
\section{Experiments}

\subsection{Experimental Setting}

\textbf{Datasets.} The ncRNA-drug resistance data were obtained from the ncRNADrug database \cite{27}. For quality control and completeness of biological attribute information, associations involving ncRNAs without expression profiles or sequence data, drugs missing SMILES information, and records that were redundant or ambiguous were excluded. The final dataset contained 1322 lncRNAs and 605 miRNAs, 216 drugs, 2109 lncRNA-drug resistance associations, and 5394 miRNA-drug resistance associations.

\noindent \textbf{Baselines.} We compared NDGCNet with several state-of-the-art computational approaches, including DLST-MDA \cite{23}, DeepLDA \cite{24}, AGCLDNA \cite{21}, and NDSGCL \cite{22}. DLST-MDA employs a multiscale CNN to learn sequence embeddings and incorporates GNNs to characterize drug structures. DeepLDA constructs an integrated similarity network of lncRNAs and drugs, where node representations are learned via hierarchical GNN for association prediction. AGCLNDA and NDSGCL represent all ncRNAs as homogeneous nodes, initialize features with prior interaction profiles, and employ different graph contrastive learning frameworks to derive ncRNA-drug resistance associations. 

\noindent \textbf{Implementation details.} Five-fold cross-validation strategy was adopted for performance evaluation, and the average metrics were reported. Supplementary Fig. S3 shows how the training hyperparameters affect the performance of NDGCNet. Six evaluation metrics were used: area under the ROC curve (AUC), area under the precision–recall curve (AUPR), accuracy (ACC), F1-score (F1), Matthews correlation coefficient (MCC), and Brier score (BS). Details of experimental setting are provided in supplementary materials.

\subsection{Performance Comparison}

To evaluate NDGCNet, we compared type-specific training with unified cross-type training on miRNA–drug and lncRNA–drug resistance prediction. Table.~\ref{Table 1} summarizes the results across all metrics, and Supplementary Fig S1 shows the ROC and PR curves obtained by different methods.

Table~\ref{Table 1} reveals a clear contrast between NDGCNet and the comparison methods. While the baseline methods generally suffer performance degradation or unstable changes when trained on the combined miRNA and lncRNA data, NDGCNet consistently benefits from unified training. Compared with type-specific training, unified NDGCNet improves all five discrimination metrics on both test sets. More pronounced improvements are observed on the lncRNA test set. More importantly, unified NDGCNet surpasses the best type-specifically trained baseline in all five discrimination metrics on both test sets. Although its BS increases slightly on the miRNA test set, it remains comparable to that obtained under type-specific training. These results demonstrate that NDGCNet enables effective learning of shared resistance patterns while mitigating interference from ncRNA-type heterogeneity. Supplementary Fig S2 illustrates the relationship between the predicted confidence scores and the observed fraction of positive samples, together with the histogram of the predicted scores. Additional cross-type experiments, where NDGCNet was trained on one ncRNA type and tested on another, are summarized in Table~\ref{Table 3}. Without using association labels from the target ncRNA type during training, NDGCNet achieved the highest AUC in both transfer directions. NDGCNet retains effective predictive capability in both transfer directions, further indicating that it captures transferable ncRNA–drug resistance patterns shared across different RNA types.

\subsection{Ablation Study}
\begin{figure}[t]
	\centering
	\includegraphics[height=0.38\textheight, keepaspectratio]{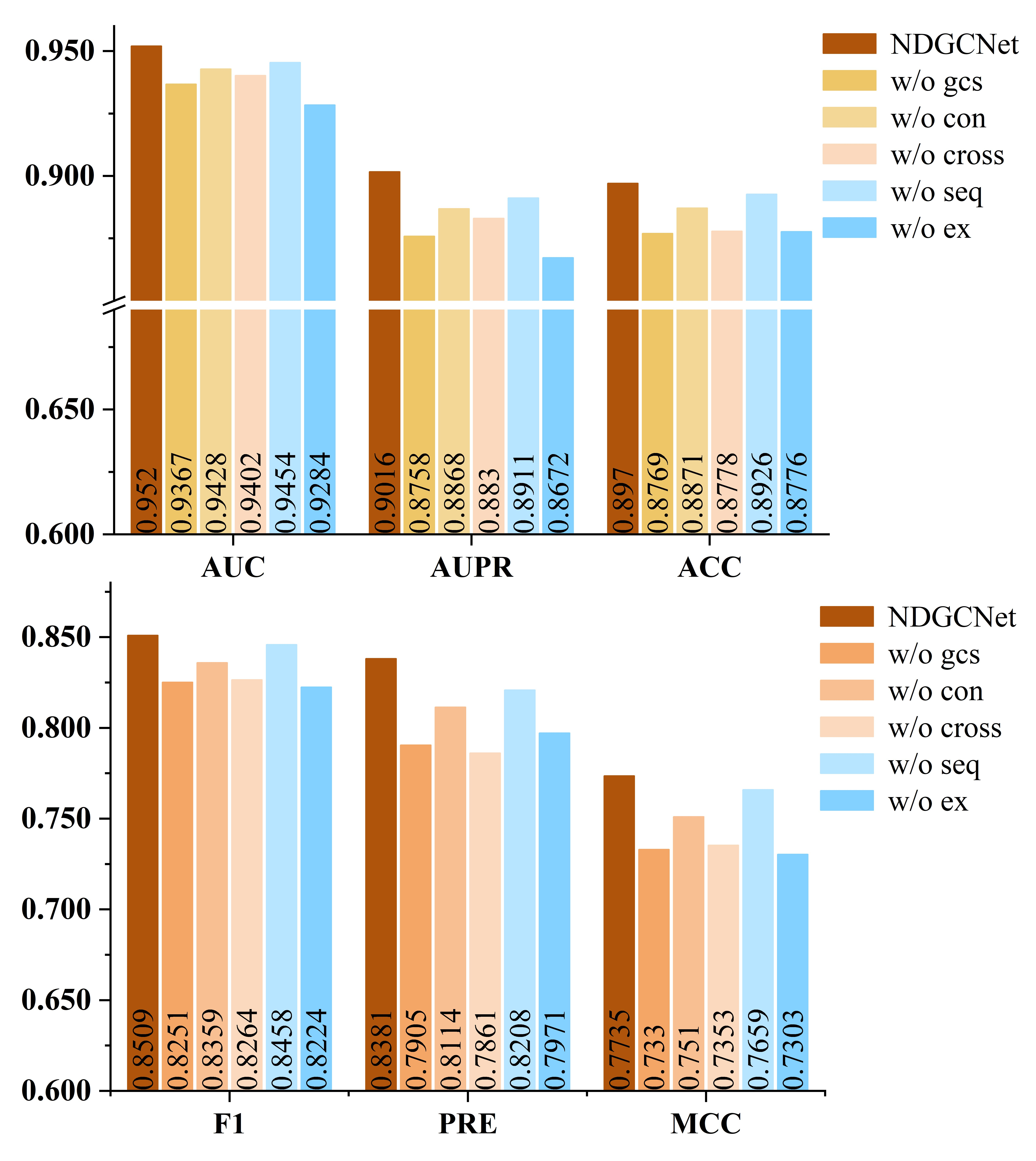}
	\caption{Ablation study of NDGCNet under unified training and testing on combined miRNA--drug and lncRNA--drug resistance data.}
	\label{Figure.6}
\end{figure}

Ablation experiments were conducted to assess the impact of each component of NDGCNet on ncRNA–drug resistance association prediction. The ablation settings are defined as follows: w/o gcs indicates the model without graph-constrained space mapping; w/o con denotes the removal of type-aware contrastive learning module; w/o cross corresponds to removing cross-attention module, leaving only MLP for prediction; and w/o seq and w/o ex represent the removal of sequence-based and expression-based features, respectively. The results are shown in Fig.~\ref{Figure.6}. Overall, removing individual component degrades performance across all evaluation metrics, indicating that each component contributes to NDGCNet. The performance degradation of w/o seq and w/o ex highlights the importance of incorporating multi-modal attribute features. The drop observed in w/o gcs suggests that graph-constrained space mapping effectively incorporates prior graph structural information into the learned representations. The degradation of w/o con supports the role of type-aware contrastive learning in preserving distinctions among different ncRNA types. Similarly, the performance drop of w/o cross highlights the importance of bidirectional cross-attention in capturing shared resistance-related patterns across ncRNA types.

\begin{table}[t]
    \centering
    {\small
    \begin{tabular*}{\columnwidth}{@{\extracolsep{\fill}}lccc@{}}
        \toprule
        Method & AUC & AUPR & F1 \\
        \midrule
        NDSGCL   & 0.1811/0.0685 & 0.2373/0.1943 & 0.1524/0.0233 \\
        AGCLNDA  & 0.4972/0.5074 & 0.3700/0.4087 & 0.4999/0.4990 \\
        DeepLDA  & 0.5459/0.6511 & 0.4892/0.5949 & 0.4725/0.5873 \\
        DLST-MDA & 0.5300/0.6467 & 0.4594/0.5953 & 0.3564/0.5429 \\
        NDGCNet  & \textbf{0.7667/0.6902} & \textbf{0.7018/0.6347}
                  & \textbf{0.6253/0.5992} \\
        \bottomrule
    \end{tabular*}
    }
    \caption{Cross-type generalization performance. The values before and
    after each slash correspond to training on lncRNA and testing on miRNA,
    and training on miRNA and testing on lncRNA, respectively.}
    \label{Table 3}
\end{table}

The ablation results of NDGCNet under different training and testing settings are reported in Table~\ref{Table 4}. The superior performance of full model indicates that the benefits of unified cross-type learning rely on tailored model design rather than merely mixing samples from different ncRNA types. Specifically, type-aware contrastive learning preserves type-specific distinctions and reduces interference caused by ncRNA heterogeneity, whereas bidirectional cross-attention captures fine-grained ncRNA–drug interactions and extracts resistance patterns shared across ncRNA types. The further performance degradation observed when both modules are removed demonstrates their complementary roles in balancing type-specific and shared representation learning, thereby enabling effective unified cross-type prediction.

\begin{table}
	\centering
	\resizebox{\columnwidth}{!}{%
		\begin{tabular}{lccccccc}
			\toprule
			Setting & Ablation & AUC & AUPR & ACC & F1 & MCC & BS \\
			\midrule
			\multirow{4}{*}{nc-lnc}
			& Full model & 0.9881 & 0.9665 & 0.9617 & 0.9431 & 0.9144 & 0.0372 \\
			& w/o con & 0.9835 & 0.9590 & 0.9546 & 0.9323 & 0.8963 & 0.0418 \\
			& w/o cross & 0.9841 & 0.9586 & 0.9522 & 0.9284 & 0.8946 & 0.0422 \\
			& w/o con\&cross & 0.9791 &0.9585 &0.9460 & 0.9220 & 0.9002 & 0.0376 \\
			\midrule
			\multirow{4}{*}{nc-mi}
			& Full model & 0.9491 & 0.8923 & 0.8893 & 0.8472 & 0.7593 & 0.1083 \\
			& w/o con & 0.9462 & 0.8910 & 0.8834 & 0.8311 & 0.7457 & 0.1114 \\
			& w/o cross & 0.9435 & 0.8878 & 0.8828 &0.8291 & 0.7412 & 0.1113 \\
			& w/o con\&cross & 0.9401 & 0.8828 & 0.8769 & 0.8253 & 0.7337 & 0.1274 \\
			\bottomrule
		\end{tabular}%
	}
	\caption{Ablation results of NDGCNet under different training-testing settings, where A-B denotes training on A and testing on B; nc, mi, and lnc denote the combined miRNA and lncRNA data, miRNA data, and lncRNA data, respectively.}
	\label{Table 4}
\end{table}

\subsection{Feature Analysis}
To evaluate the representation learning capability of NDGCNet, we analyzed the separability of positive and negative ncRNA–drug samples in the learned embedding space using t-SNE visualization and the Silhouette Score. The initial pair features yield a Silhouette Score of only 0.0046, indicating substantial overlap between positive and negative samples. In comparison, the pair representations learned by NDGCNet achieve a Silhouette Score of 0.2747, indicating that NDGCNet substantially improves pair-level discriminability for ncRNA–drug resistance association prediction.

We further examined whether type-aware contrastive learning enhances the separation of lncRNAs and miRNAs. The ncRNA embeddings learned without type-aware contrastive learning obtain a Silhouette Score of 0.1465, indicating limited separability between the two ncRNA types. After incorporating this module, the score increases to 0.4180, demonstrating that type-aware contrastive learning promotes more distinct type-specific representations and prevents the intrinsic characteristics of different ncRNA types from being obscured during unified training. Such type awareness is crucial for joint learning from heterogeneous lncRNA and miRNA data, reducing cross-type interference while enabling information sharing.

\begin{figure}
	\centering
	\includegraphics[width=0.45\textwidth]{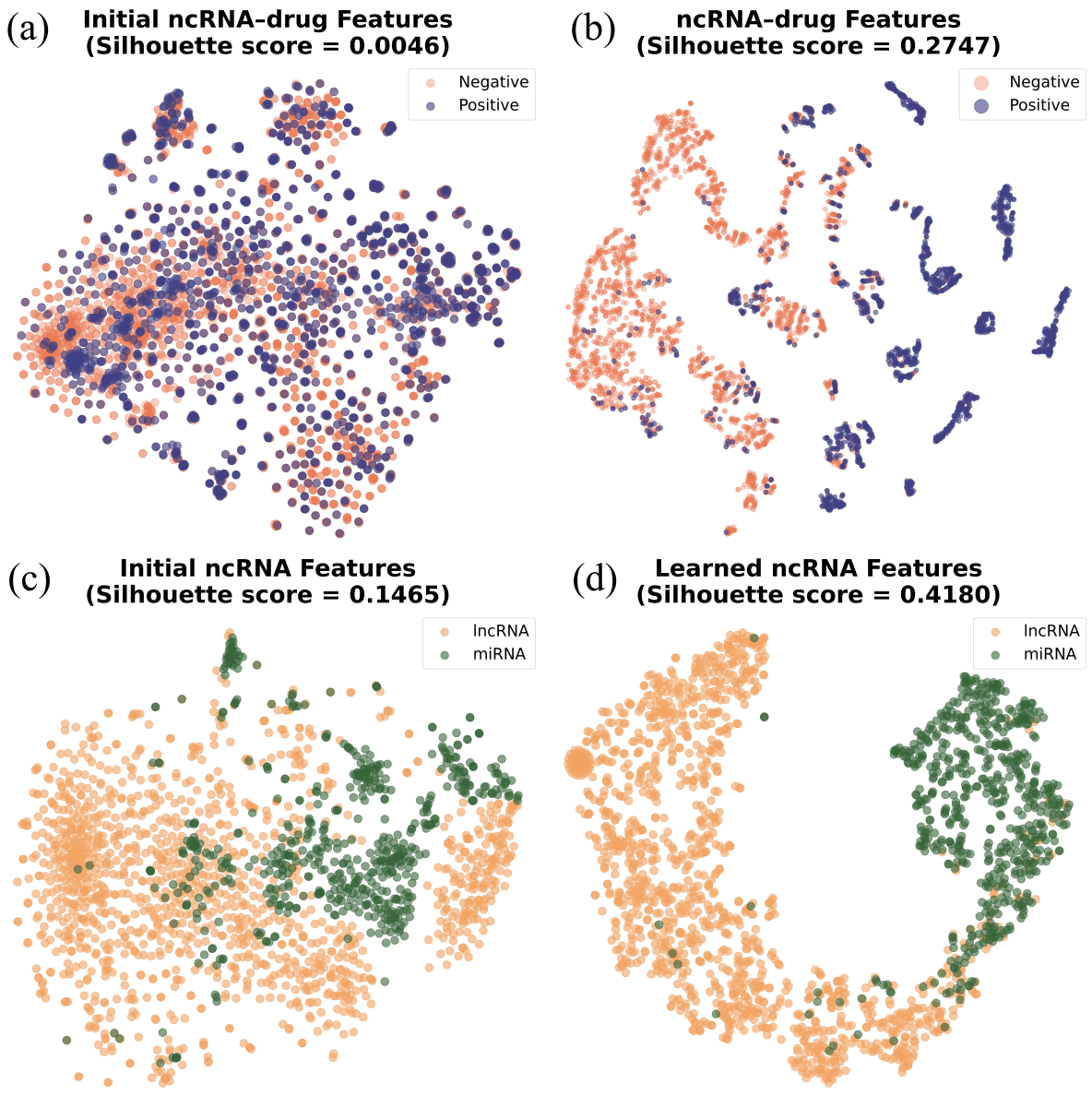}  
	\caption{Feature analysis of NDGCNet. Visualization of (a) initial ncRNA–drug pair features, (b) ncRNA–drug pair features learned by NDGCNet, (c) initial lncRNA and miRNA features, and (d) ncRNA-type-specific embeddings learned via type-aware contrastive learning in NDGCNet.}
	\label{Figure.7}
\end{figure}

As shown in Fig.~\ref{Figure.7}, the t-SNE visualizations are consistent with the quantitative results. After representation learning, positive and negative pair representations exhibit substantially reduced overlap and more evident class-specific organization. Meanwhile, the ncRNA embeddings learned with type-aware contrastive learning form clearer type-specific clusters, with improved separation between lncRNAs and miRNAs. Taken together, these results demonstrate two complementary representation capabilities of NDGCNet: learning discriminative pair-level features for resistance association prediction and preserving type-specific ncRNA characteristics under the unified cross-type learning setting. They also provide evidence that the type-aware contrastive learning module contributes to controlling ncRNA heterogeneity rather than allowing different ncRNA types to become indiscriminately mixed in the latent space.

\subsection{Case Study}
To simulate a realistic cold-start scenario, we re-partitioned the dataset at the ncRNA level rather than at the interaction level. Specifically, ncRNAs in the test set were completely excluded from the training phase, ensuring that no interactions associated with these ncRNAs were available during model training. After model inference, all candidate ncRNA-drug pairs involving unseen ncRNAs were ranked according to the predicted association scores. The top 30 highest-scoring ncRNA-drug pairs are listed in Supplementary Table S1, indicating that most of these predictions are supported by existing biological experiments. For brevity, a single representative reference is listed for each ncRNA-drug pair. For instance, lncRNA AC026471.4 has been experimentally implicated in chemotherapy resistance, supporting its association with oxaliplatin \cite{34}. 

Notably, no experimental evidence has yet been reported to support a resistance-related association between hsa-miR-518d-3p and fluorouracil. Nevertheless, this miRNA-drug pair achieved a high prediction score in our model, suggesting a potential and previously unrecognized association. Overall, NDGCNet can identify potential ncRNA targets associated with drug resistance in cold-start settings, demonstrating its practical applicability.

\section{Conclusion}
This paper proposes NDGCNet, a novel unified framework for cross-type ncRNA–drug resistance association prediction. NDGCNet integrates three synergistic components including CNN-based multi-modal feature extractor (CMFE), cross-attention fusion predictor (CAFP) and graph-constrained space mapping module (GCSM). To preserve type-specific biological signatures of diverse ncRNAs, the CMFE refines multi-modal features through type-aware contrastive learning. The CAFP captures shared resistance association patterns across different ncRNA types for facilitating cross-type knowledge transfer. The GCSM optimizes ncRNA representations by aligning homogeneous biological relations with similarity graph structures. Extensive experiments validate that NDGCNet outperforms state-of-the-art methods across diverse experimental settings and multiple evaluation metrics. Ablation studies confirm the critical contribution of each individual module to the overall performance. Moreover, case studies indicate that NDGCNet can effectively identify ncRNA-drug resistance associations for unseen ncRNA targets, highlighting its practical value for novel biological discovery.

\section*{Acknowledgments}
This work was supported by the National Natural Science Foundation of China (No.62302359, 62302378 and 62672388), Shenzhen Medical Research Fund (No.C2501016), and the Entrepreneurship Talent Project of Qin Chuang Yuan under Grant (No.QCYRCXM2023-115). 

\bibliography{aaai2027}



\section*{Supplementary material}

# Supplementary Information

## 1. Details of Feature Construction

**Drug structure feature.** The biological activity of a compound is largely determined by its molecular structure, while fingerprints serve as quantitative descriptors for analyzing compound similarity computationally. We obtained drug structural information from the PubChem (Kim, et al., 2025). Drug latent representations were obtained using ChemBERTa (Singh, et al., 2025) by employing multi-task regression alongside masked language modeling, enabling the capture of transferable chemical semantics. The procedure can be expressed as follows:

$$\mathbf{H}_d^l = \text{CheBERTa}(\mathbf{H}_d^{(l-1)}), \tag{1}$$

where $\mathbf{H}_d^0$ denotes the initial embeddings of all drug molecules, with each column $h_i^0$ encoding the vector representation of the SMILES string for the $i$-th drug. $\mathbf{H}_d$ represents the drug feature matrix.

**ncRNA sequence feature.** To encode ncRNA sequence information, the nucleotide sequences of ncRNA were collected from miRbase (Kozomara, et al., 2019) and NCBI (Schoch, et al., 2020). We employed RNAincoder (Wang, et al., 2023), which integrates multiple encoding strategies to generate complementary representations. Specifically, sequence features were derived by combining heterogeneous descriptors that capture information at both nucleotide and functional levels, including codon usage, transcript entropy, guanine-cytosine content, k-mer composition, nucleotide composition, open reading frame information, and pseudo-protein features. These feature matrices were concatenated and passed through a linear transformation to obtain a unified sequence representation. The resulting ncRNA sequence feature is denoted as $\mathbf{H}_s$ and computed as:

$$\mathbf{H}_s = \text{Linear}(\mathbf{H}_s^1 \,||\, \mathbf{H}_s^2 \,||\, \cdots \,||\, \mathbf{H}_s^n), \tag{2}$$

where $(\mathbf{H}_s^1 \,||\, \mathbf{H}_s^2 \,||\, \cdots \,||\, \mathbf{H}_s^n)$ represents the concatenation of different feature matrices, and $\text{Linear}(\cdot)$ represent the linear transformation operation.

## 2. Details of Experimental Setting

**Implementation details.** In each fold, four subsets are used for model training, while the remaining subset is reserved for testing. The candidate pool for negative sampling consisted of ncRNA-drug pairs with no recorded resistance association in the dataset. Pairs were sampled uniformly without replacement from this pool, yielding one sampled negative per positive pair during training and two per positive pair during testing. Hyperparameter selection was performed through grid search, resulting in a training configuration of 300 epochs, a learning rate of 0.0005, a batch size of 512, and 2 CNN layers. Figure S3 shows how AUC and AUPR vary with the number of training epochs, the number of CNN layers, the learning rate, and the batch size. The experiments are conducted on a workstation equipped with an AMD EPYC 7K62 48-core processor and four NVIDIA GeForce RTX 5090 GPUs.

**Sensitivity to the number of cross-type positive pairs.** The number of cross-type

positive pairs per branch was varied over K {128, 512, 1024} using the same five folds and negative samples, with all other hyperparameters held fixed. Each sensitivity run used 100 training epochs. Among the three settings, K=512 yielded the highest mean AUC (0.8960) and AUPR (0.8243) on the miRNA test set. On the lncRNA test set, mean AUC ranged from 0.9655 to 0.9674, with the highest value at K=1024. These results support K=512 as a common default for both tasks.

**Evaluation metrics.** AUC and AUPR evaluate the overall discriminative ability of the model under varying thresholds, with higher values indicating better prediction. MCC provides a balanced assessment of prediction quality, especially on imbalanced datasets, while BS measures the calibration of predicted probabilities by computing the mean squared difference between predicted scores and true labels. BS is calculated as:

$$BS = \frac{1}{N}\sum_{i=1}^{N}(\widehat{y_i} - y_i), \tag{3}$$

where $N$ is the number of samples, $\widehat{y_i}$ denotes the predicted probability for the $i$-th sample, and $y_i$ is the corresponding true label. MCC is defined as:

$$MCC = \frac{TP \times TN - FP \times FN}{\sqrt{(TP+FP)(TP+FN)(TN+FP)(TN+FN)}}, \tag{4}$$

where $TP$, $TN$, $FP$, and $FN$ denote the numbers of true positives, true negatives, false positives, and false negatives, respectively.

## 3. Details of Case Study

To simulate a realistic cold-start scenario, we re-partitioned the dataset at the ncRNA level rather than at the interaction level. Specifically, ncRNAs in the test set were completely excluded from the training phase, ensuring that no interaction edges associated with these ncRNAs were available during model training. After model inference, all candidate ncRNA-drug pairs involving unseen ncRNAs were ranked according to the predicted association scores. The top 30 highest-scoring ncRNA-drug pairs are listed in Table S1, indicating that most of these predictions are supported by existing experiments. For brevity, a single representative reference is listed for each ncRNA-drug pair. For instance, lncRNA AC026471.4 has been experimentally implicated in chemotherapy resistance, supporting its association with oxaliplatin (Luo, et al., 2021). Similarly, hsa-miR-30b-5p has been identified as a hypoxia-related biomarker in colorectal cancer, where hypoxia-induced microRNA remodeling was shown to alter metabolic profiles and contribute to 5-fluorouracil resistance, supporting its predicted association with this drug (Nijhuis, et al., 2017). Notably, no experimental evidence has yet been reported to support a resistance-related association between hsa-miR-518d-3p and fluorouracil. Nevertheless, this miRNA-drug pair achieved a high prediction score in our model, suggesting a potential and previously unrecognized resistance association. In summary, NDGCNet is able to effectively identify potential ncRNA targets related to drug resistance in cold-start settings, highlighting its robustness and practical applicability in real-world scenarios.

# 4. Supplementary Figures

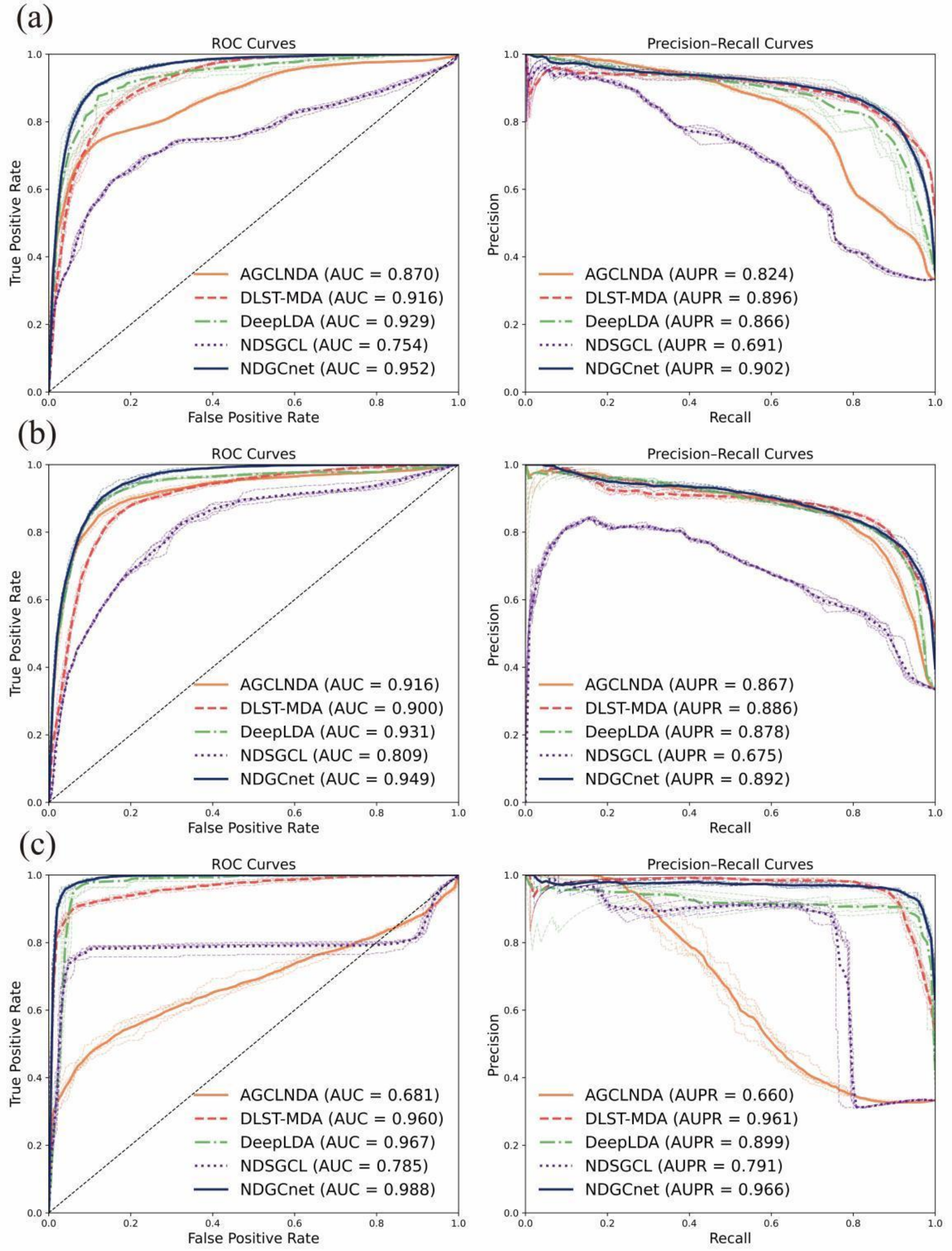



**Fig S1**. ROC and PR curves of different methods for ncRNA–drug resistance association prediction under different training–testing settings: models trained on the ncRNA training set and tested on (a) the ncRNA test set; (b) the miRNA test set; (c) the lncRNA test set.

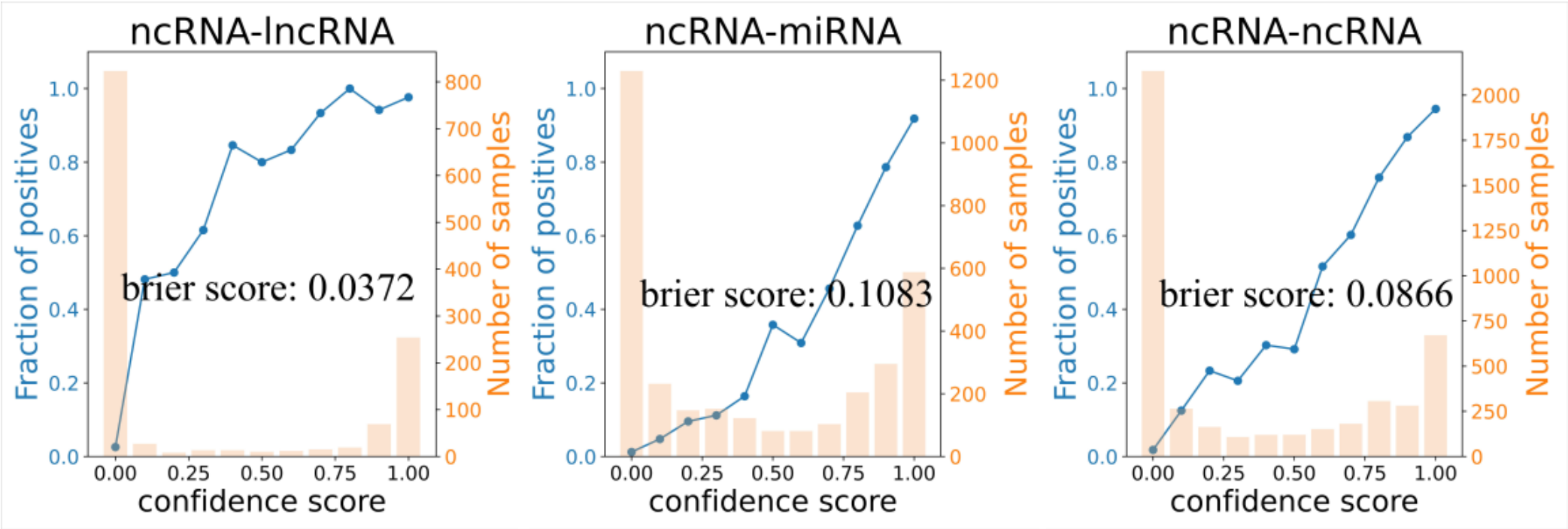


**Fig S2.** Reliability diagrams of probability predictions under different training–testing configurations.

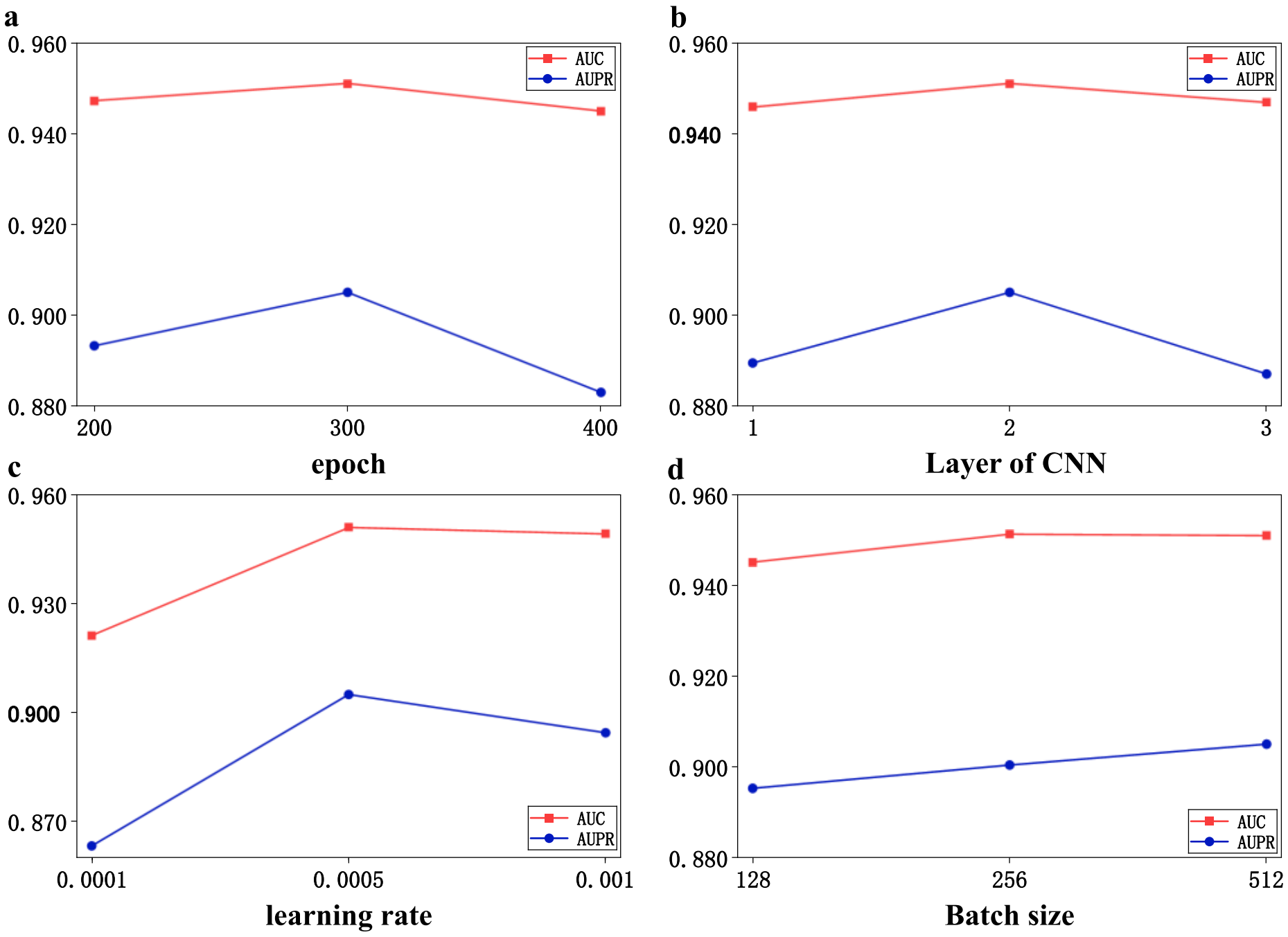


**Fig S3.** Sensitivity of NDGCNet to four training hyperparameters. AUC and AUPR are shown for different values of (a) the number of training epochs, (b) the number of CNN layers, (c) the learning rate, and (d) the batch size.

## 5. Supplementary Tables

**Table S1. Top 30 ncRNA-drug resistance associations predicted by NDGCNet.**

| Rank | ncRNA | Drug | Evidence (PMID) |
| --- | --- | --- | --- |
| 1 | AC026471.4 | Oxaliplatin | 33764843 |
| 2 | LINC01116 | Gemcitabine | 31514732 |
| 3 | EPB41L4A-AS1 | Cisplatin | 30556928 |
| 4 | AC254562.2 | Gemcitabine | 33436545 |

| Rank | ncRNA | Drug | Evidence (PMID) |
| --- | --- | --- | --- |
| 5 | AL390318.1 | Gemcitabine | 33764843 |
| 6 | AC026471.4 | Fluorouracil | 33764843 |
| 7 | AL133215.2 | Gemcitabine | 33436545 |
| 8 | hsa-mir-30B-5P | Fluorouracil | 28207045 |
| 9 | hsa-mir-30B-5P | Cisplatin | 27423381 |
| 10 | HOXC-AS1 | Gemcitabine | 33436545 |
| 11 | AC091180.3 | Oxaliplatin | 33764843 |
| 12 | LINC00942 | Gemcitabine | 33436545 |
| 13 | LINC01234 | Gemcitabine | 33436545 |
| 14 | hsa-mir-217-5P | Fluorouracil | 31089750 |
| 15 | hsa-mir-217-5P | Cisplatin | 25234467 |
| 16 | hsa-mir-203A-3P | Fluorouracil | 24039897 |
| 17 | hsa-mir-203A-3P | Cisplatin | 29187903 |
| 18 | hsa-mir-576-3P | Cisplatin | 25703099 |
| 19 | hsa-mir-205-5P | Oxaliplatin | 31018951 |
| 20 | hsa-mir-518D-3P | Fluorouracil | Unknown |
| 21 | hsa-mir-1269A | Cisplatin | 33753779 |
| 22 | hsa-mir-375-3P | Doxorubicin | 27466996 |
| 23 | hsa-mir-148B-3P | Cisplatin | 22614869 |
| 24 | hsa-mir-204-5P | Cisplatin | 22847808 |
| 25 | hsa-mir-642A-5P | Cisplatin | Unknown |
| 26 | hsa-mir-375-3P | Paclitaxel | 25330011 |
| 27 | hsa-mir-302D-3P | Temozolomide | Unknown |
| 28 | MEG3 | Gemcitabine | 29328401 |
| 29 | hsa-mir-199B-5P | Vemurafenib | Unknown |
| 30 | HSA-MIR-196B-5P | Doxorubicin | 18645025 |



\end{document}